\documentclass[letterpaper]{article} 
\usepackage[preprint]{aaai2027}  
\usepackage[hyphens]{url}  
\usepackage{graphicx} 
\usepackage{natbib}  
\usepackage{caption} 
\usepackage{algorithm}
\usepackage{algorithmic}

\usepackage{newfloat}
\usepackage{listings}
\DeclareCaptionStyle{ruled}{labelfont=normalfont,labelsep=colon,strut=off} 
\floatstyle{ruled}
\newfloat{listing}{tb}{lst}{}
\floatname{listing}{Listing}

\usepackage{booktabs}
\usepackage{colortbl} 

\title{\raisebox{-0.15em}{\includegraphics[height=1.2em]{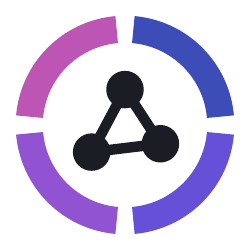}}\enspace OmniSG: Omni-modal Scene Graph Parser}

\author{
    Yue Zhang$^1$, Yixin Yan$^1$, Shengqiong Wu$^2$\corresponding
}
\affiliations{
    $^1$National University of Singapore, $^2$University of Oxford
}

\newif\ifshowtodo
\showtodotrue
\ifshowtodo
  
\else
  \usepackage{comment}
  \excludecomment{todolist}
\fi

\makeatletter
\@ifpackagewith{aaai2027}{preprint}{%
  \definecolor{paperlink}{RGB}{0,70,140}%
  \usepackage[colorlinks=true,allcolors=paperlink]{hyperref}%
}{}
\makeatother

\begin{document}

\maketitle

\begin{abstract}
Scene graphs represent a scene as object instances and their relations.
Existing parsers are trained for a single modality on a fixed vocabulary, and asking a vision-language model (VLM) to generate a scene graph directly yields few objects, without grounded and persistent instances.
We present OmniSG, a training-free parser that produces grounded, open-vocabulary scene graphs for images, videos, and 3D scenes, and also accepts text and RGB-D input.
In its Node-First parsing, a VLM discovers the objects, a segmentation model grounds them as instances, and the VLM then judges relations pair by pair; videos and 3D scenes reuse this image core and link instances across frames and views.
Because neither recall against fixed-vocabulary annotations nor image-text similarity can assess open-vocabulary outputs, humans judge every predicted object and relation.
On VG150 images, PVSG videos, and 3DSSG and ScanNet++ scenes, OmniSG finds the most correct end-to-end triples in all three modalities, about 1.8 times as many as triple-first generation on images and 6.4 times as many as direct generation on videos, at the cost of lower relation precision. The project page: \url{https://github.com/scene-graph/OmniSG}.
\end{abstract}

\section{Introduction}
\label{sec:intro}

\begin{figure*}[t]
\centering
\includegraphics[width=0.9\textwidth]{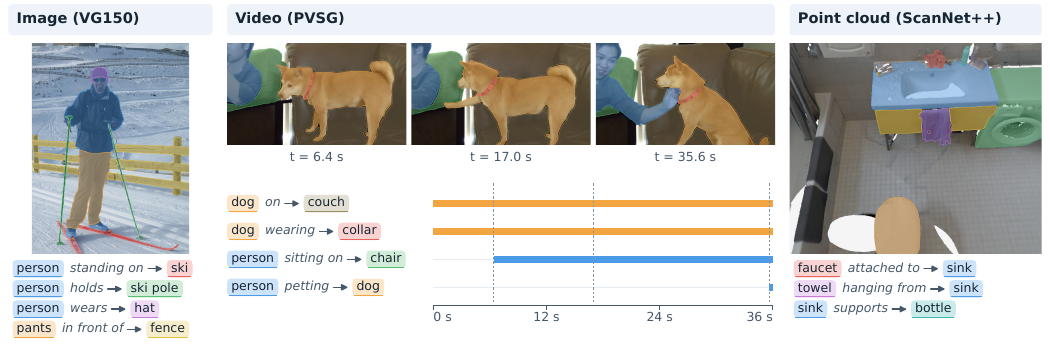}
\vspace{-2mm}
\caption{Open-vocabulary scene graphs generated by OmniSG from an image, a video, and a 3D scene, without any training.}
\label{fig:teaser}
\vspace{-3mm}
\end{figure*}

Scene graphs represent a scene as object instances and their relations (Fig.~\ref{fig:teaser}), and support visual question answering, image captioning, and robot planning \citep{johnson2015image,hudson2019gqa,yang2019autoencoding,rana2023sayplan,gu2024conceptgraphs}.
Most scene graph generation methods, however, are trained on predefined object and predicate vocabularies and cannot represent concepts outside them \citep{krishna2017visual,xu2017scene,zellers2018neural}.
They are also developed separately for images, videos, and 3D scenes, so each modality requires its own parser \citep{yang2022psg,ji2020action,yang2023pvsg,wald2020learning,koch2024open3dsg}.
USG \citep{wu2025usg} unifies parsing across modalities, but its vocabulary remains bounded by the scene graph annotations used for training.

Vision-language models (VLMs) make a unified, open-vocabulary parser possible: they accept diverse inputs and describe objects and relations in free text without task-specific training \citep{bai2023qwenvl,zhu2024llava,wu2026modeling,zheng2025video}.
Existing VLM-based parsers, however, each target a single modality, such as images \citep{li2024pixels,dutta2025openworld}, videos \citep{li2025samjam}, or 3D scenes \citep{gu2024conceptgraphs,werby2024hovsg}.
This raises a question: \textit{how can a single VLM serve as the backbone of an open-vocabulary parser for text, images, videos, and 3D scenes without task-specific training?}

Answering it requires solving three problems.
\textbf{First}, when a VLM generates the scene graph in one pass, it describes the salient objects and omits the others, and its localization degrades as the number of objects grows.
\textbf{Second}, predictions made independently for each frame or view have no persistent instance identity, whereas a video graph must link the same object over time and a 3D graph must link it across views \citep{li2025samjam}.
\textbf{Third}, evaluating open-vocabulary scene graphs is challenging.
Recall@K and its open-vocabulary variants may overlook valid predictions that use different wording or describe objects and relations missing from the annotations \citep{xu2017scene,li2024pixels,chen2024ovsgtr,dutta2025openworld,neau2026relateanything}.
Recall at large $K$ can also hide low precision, as observed when large multimodal models generate scene graphs \citep{cui2025closer}.
Reference-free scoring based on image-text embedding similarity \citep{hessel2021clipscore,neau2025relclip}, as we show in Sec.~\ref{sec:similarity}, poorly distinguishes correct from incorrect predictions.

To address the first two problems, we present \textbf{OmniSG}, a unified, training-free parser that establishes grounded object instances before predicting their relations.
In this \emph{Node-First} parsing, a VLM first discovers the objects, a promptable segmentation model \citep{kirillov2023sam,carion2026sam3} grounds them as instance masks, and the VLM then predicts relations from zoomed views of pairs of grounded instances.
Images, videos, and 3D scenes share this image-based core: for videos, OmniSG associates keyframe instances into tracks, and for 3D scenes, it fuses masks from rendered views into 3D instances.
OmniSG also supports text and RGB-D inputs.
To solve the third problem, we evaluate with human annotation.
On 50 images from VG150~\citep{krishna2017visual}, 10 videos from PVSG~\citep{yang2023pvsg}, and 5 3D-scenes from 3DSSG~\citep{koch2024open3dsg} and ScanNet++~\citep{yeshwanth2023scannetpp}, annotators judge every object and relation predicted by the compared methods, and we report both precision and the number of correct predictions.

Under this evaluation, OmniSG finds the most correct results in every modality.
On the VG150 images, it produces 865 correct end-to-end triples, in which both objects and the relation are correct, compared with 464 for direct VLM generation and 470 for a triple-first pipeline; on the PVSG videos, it produces 380, compared with 59 for direct generation.
Without segmentation-based grounding, this gain over direct generation disappears: broader object discovery yields more correct triples only when the discovered instances are reliably grounded.

Our contributions are summarized as follows:
\begin{itemize}
    \item We present OmniSG, a training-free parser that produces grounded, open-vocabulary scene graphs for images, videos, and 3D scenes, and also parses text.·
    \item We propose Node-First parsing, which grounds object instances before predicting their relations, to overcome the limited coverage, imprecise localization, and inconsistent instance identity of direct VLM generation.
    \item We evaluate by human judgment of every predicted object and relation, and show that OmniSG finds the most correct triples in every modality.
\end{itemize}

\section{Related Work}
\label{sec:related}

\paragraph{Scene graph generation with fixed vocabularies.}
Scene graphs were introduced for image retrieval \citep{johnson2015image}, and most parsers since have been trained for one modality on a fixed vocabulary \citep{chang2023survey}. For images, methods such as Neural Motifs \citep{zellers2018neural} learn the 150 object classes and 50 predicates of VG150 \citep{xu2017scene,krishna2017visual}. For videos, VRDFormer \citep{zheng2022vrdformer} and OED \citep{wang2024oed} predict relations between object tracks on Action Genome \citep{ji2020action}, VidOR \citep{shang2019annotating}, and PVSG \citep{yang2023pvsg}. In 3D, 3DSSG \citep{wald2020learning} defines scene graphs on 3RScan reconstructions \citep{wald2019rio}, and Open3DSG \citep{koch2024open3dsg} and \citet{chen2024clipdriven} extend them to an open vocabulary with CLIP. 
DiscoSG \citep{lin2025discosg} parses scene graphs from text. 
USG \citep{wu2025usg} unifies these modalities in one parser, but trains it on scene graph annotations, which bounds its vocabulary. OmniSG covers the same modalities without training.

\paragraph{Scene graphs from vision-language models.}
PGSG \citep{li2024pixels} and VL-IRM \citep{min2025vlirm} use VLMs for open-vocabulary relations but are still trained or fine-tuned on scene graph data. Training-free methods prompt foundation models directly, and each targets one modality: \citet{dutta2025openworld} generate image scene graphs through prompting and pair refinement, SAMJAM \citep{li2025samjam} generates video scene graphs frame by frame and matches them to masks tracked by SAM2 \citep{ravi2025sam2}, and ConceptGraphs \citep{gu2024conceptgraphs} and HOV-SG \citep{werby2024hovsg} build 3D scene graphs from RGB-D sequences. SAMJAM generates relations first and then attaches their endpoints, which is close to our Triple-First baseline. 
OmniSG instead discovers the nodes first, grounds them with promptable segmentation \citep{kirillov2023sam,carion2026sam3}, and then judges relations pair by pair, with one image-based core for all three modalities.

\paragraph{Evaluation of open-vocabulary scene graphs.}
Recall@K and mean Recall@K \citep{xu2017scene} remain the main metrics of open-vocabulary methods \citep{li2024pixels,min2025vlirm,chen2024ovsgtr,hu2026flowsg} and open-world benchmarks \citep{dutta2025openworld,neau2026relateanything}, although they match predictions against incomplete annotations and can hide low precision \citep{cui2025closer}. 
Reference-free scoring is an alternative: CLIPScore \citep{hessel2021clipscore} rates image captions by image-text embedding similarity, and RelCLIPScore \citep{neau2025relclip} extends it to relations. 
In Sec.~\ref{sec:similarity}, we test SigLIP2 \citep{tschannen2025siglip2} and RelCLIPScore with NegCLIP \citep{yuksekgonul2023negclip}, find that neither separates correct from incorrect predictions, and therefore rely on human judgment.

\begin{figure*}[t]
\centering
\includegraphics[width=0.9\textwidth]{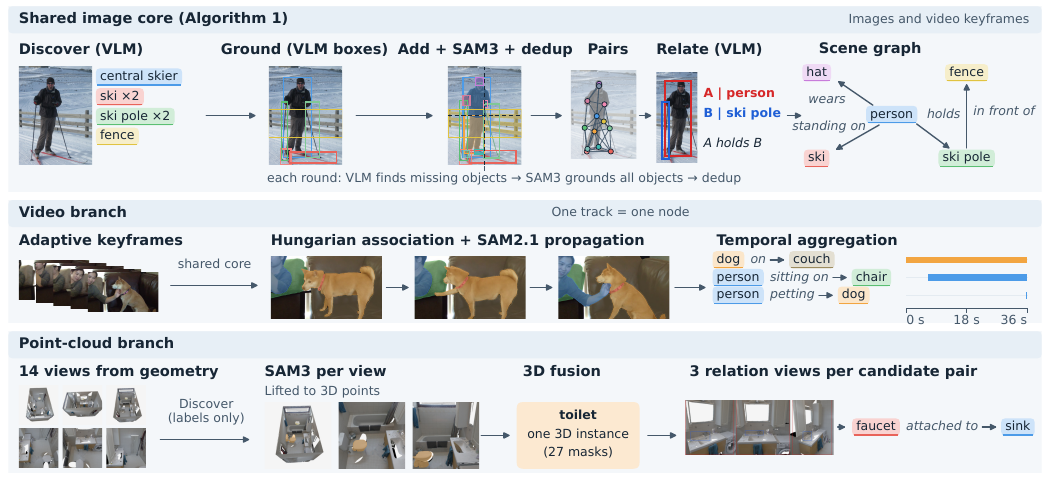}
\caption{Overview of OmniSG. \emph{Top}: the image core discovers objects, grounds them, and judges relations between candidate pairs on zoomed panels. \emph{Middle}: videos run the core on keyframes, link the instances into tracks, and aggregate relations over time. \emph{Bottom}: 3D scenes are rendered into views, the masks of discovered objects are lifted to 3D and fused into instances, and each pair is judged on views selected for it.}
\label{fig:pipeline}
\end{figure*}

\section{OmniSG}
\label{sec:method}

We design OmniSG around \emph{Node-First} parsing: it establishes grounded object instances before predicting relations, so that every relation connects instances that are already localized and uniquely identified (Fig.~\ref{fig:pipeline}).
After defining the output representation (Sec.~\ref{sec:problem}), we describe the image core, which discovers objects with a VLM, grounds them with a segmentation model, and predicts relations between candidate pairs (Sec.~\ref{sec:pipeline}).
Videos and 3D scenes reuse this core on keyframes and rendered views, and associate the resulting observations into tracks (Sec.~\ref{sec:modality}) and 3D instances (Sec.~\ref{sec:pointcloud}).

\subsection{Problem Definition}
\label{sec:problem}

Given an image, a video, or a 3D scene, OmniSG outputs a scene graph $G=(V,E)$.
Each node $v_i=(l_i,a_i,g_i)\in V$ is an object instance with a label $l_i$, attributes $a_i$, and a grounding $g_i$: a box and mask $(b_i,m_i)$ for images, a track of per-frame boxes and masks for videos, and a 3D point set with an oriented bounding box for 3D scenes.
Each edge $e_{ij}=(v_i,r_{ij},v_j)\in E$ is a directed relation with predicate $r_{ij}$; in videos, it also carries a time span.
Labels and predicates are free text, with no predefined vocabulary.
We denote the VLM by $\mathcal{F}$ and the segmentation model, SAM3 \citep{carion2026sam3}, by $\mathcal{S}$.
OmniSG also accepts a text description, which $\mathcal{F}$ parses directly into nodes and edges, and an RGB-D sequence, which is fused into a 3D reconstruction and handled as a 3D scene.

\subsection{Image}
\label{sec:pipeline}

An image $I$ is parsed in five steps (Fig.~\ref{fig:pipeline}, top; Algorithm~\ref{alg:node-first}).

\paragraph{Object discovery.}
The nodes should cover the whole scene and keep instances of one category apart.
In one call, $\mathcal{F}$ lists every instance that can be localized individually,
\begin{equation}
    C=\mathcal{F}_{\mathrm{disc}}(I)=\{(l_k,a_k,d_k)\}_{k=1}^{n},
    \label{eq:discover}
\end{equation}
where the description $d_k$ distinguishes instance $k$ from the others with the same label, such as \emph{the person on the left wearing a blue shirt}.

\paragraph{Grounding.}
Each candidate is grounded in two stages.
$\mathcal{F}$ first boxes all candidates of one label jointly, $b_k=\mathcal{F}_{\mathrm{box}}(I,C)_k$, so that their descriptions yield distinct boxes.
Since these boxes are often imprecise, $\mathcal{S}$ then segments every instance of each label $l$ from the text prompt alone, $M_l=\mathcal{S}(I,l)$, and a one-to-one assignment by box IoU maps the candidates to masks:
\begin{equation}
    g_k=\left\{\begin{array}{ll}
    (\mathrm{box}(m),\,m) & \mbox{if $k$ is matched to } m\in M_{l_k},\\
    (b_k,\,\emptyset) & \mbox{otherwise,}
    \end{array}\right.
    \label{eq:ground}
\end{equation}
where ambiguous matches are resolved by $\mathcal{F}$ (Appendix~\ref{app:impl-image}).
This matching is repeated on all nodes after each supplementary round.

\paragraph{Supplementary discovery and deduplication.}
One pass misses small, background, and occluded objects.
In each of at most $R=2$ rounds, $\mathcal{F}$ sees the current nodes drawn on $I$ and returns the missing instances $\mathcal{F}_{\mathrm{sup}}(I,V)$, on the full image and on $2\times2$ tiles; they are boxed by $\mathcal{F}_{\mathrm{box}}$ and, after all nodes are re-grounded by $\mathcal{S}$, added to $V$.
Two nodes whose boxes overlap strongly are merged if $\mathcal{F}$ judges them to be the same instance.
The loop stops when a round adds no node.

\paragraph{Candidate pairs.}
Judging all $O(|V|^2)$ pairs is costly, whereas related objects usually touch or lie close to each other.
OmniSG therefore keeps
\begin{equation}
    P=\{(i,j): b_i\cap b_j\neq\emptyset\}\,\cup\,\{(i,j): v_j\in\mathcal{N}(v_i)\},
    \label{eq:pairs}
\end{equation}
where $\mathcal{N}(v_i)$ contains the two nearest neighbors of $v_i$ by box center, or three for persons and small objects.

\paragraph{Relation inference.}
To judge a pair, $\mathcal{F}$ must see both objects clearly and know which two instances are meant.
For each $(i,j)\in P$, the enlarged union of $b_i$ and $b_j$ is cropped into a panel $x_{ij}$ in which $v_i$ and $v_j$ are marked by a red and a blue box, and
\begin{equation}
    E=\mathrm{Norm}\Big(\bigcup_{(i,j)\in P}\{(v_i,r,v_j): r\in\mathcal{F}_{\mathrm{rel}}(x_{ij})\}\Big).
    \label{eq:relate}
\end{equation}
$\mathcal{F}_{\mathrm{rel}}$ returns only relations visible in the panel, in a single direction per pair, and the empty set when the evidence is insufficient; $\mathrm{Norm}$ canonicalizes predicate directions and removes duplicates (Appendix~\ref{app:impl-image}).

\begin{algorithm}[t]
\caption{Node-First scene graph parsing for one image}
\label{alg:node-first}
\small
\begin{algorithmic}[1]
\REQUIRE image $I$; number of supplementary rounds $R$
\ENSURE scene graph $G=(V,E)$
\STATE $C \gets \mathcal{F}_{\mathrm{disc}}(I)$ \COMMENT{discovery, Eq.~(\ref{eq:discover})}
\STATE $V \gets \mathcal{F}_{\mathrm{box}}(I, C)$ \COMMENT{VLM boxes}
\STATE $V \gets \textsc{Dedup}(I, V)$
\FOR{$r = 1$ \TO $R$}
  \STATE $V' \gets \mathcal{F}_{\mathrm{box}}(I, \mathcal{F}_{\mathrm{sup}}(I, V))$ \COMMENT{missed objects}
  \STATE $(V, V') \gets \textsc{SegMatch}(I, V \cup V')$ \COMMENT{$\mathcal{S}$, Eq.~(\ref{eq:ground})}
  \STATE $V' \gets \textsc{Dedup}(I, V' \mid V)$ \COMMENT{existing nodes are kept}
  \STATE \textbf{if} $V' = \emptyset$ \textbf{then break}
  \STATE $V \gets V \cup V'$
\ENDFOR
\STATE \textbf{if} $R = 0$ \textbf{then} $V \gets \textsc{SegMatch}(I, V)$
\STATE $P \gets$ candidate pairs of $V$ \COMMENT{Eq.~(\ref{eq:pairs})}
\STATE $E \gets$ relations of $P$ \COMMENT{Eq.~(\ref{eq:relate})}
\RETURN $G = (V, E)$
\end{algorithmic}
\end{algorithm}

\subsection{Video}
\label{sec:modality}

A video graph needs one node per object over time, but the image core parses frames independently (Fig.~\ref{fig:pipeline}, middle).

\paragraph{Keyframe parsing.}
Since adjacent frames are largely redundant, OmniSG samples $n=\mathrm{clamp}(\lceil T/8\,\mathrm{s}\rceil,4,40)$ keyframes from a video of duration $T$, more densely where the content changes quickly, and runs the image core on each, giving $G_k=(V_k,E_k)$.

\paragraph{Instance association.}
Instances of one object on different keyframes must share a node.
SAM2.1 \citep{ravi2025sam2} propagates the mask of every track $t$ between keyframes, and on keyframe $k$ the Hungarian algorithm assigns the instances $d\in V_k$ to tracks by
\begin{equation}
    s(d,t)=\lambda_1\mathrm{IoU}(b_d,\hat b_t)+\lambda_2\,c(d,t)+\lambda_3\mathbf{1}[l_d=l_t],
    \label{eq:assoc-main}
\end{equation}
where $\hat b_t$ is the propagated box of $t$ and $c$ decreases with the distance between box centers (Eq.~\ref{eq:association}).
An unmatched instance starts a new track, a track that drifts far from its matched instance is re-anchored to it, and each track forms one node of $V$.

\paragraph{Relation aggregation.}
Keyframe relations are mapped to track pairs and split into time spans.
When adjacent keyframes give different predicates for a pair, such as \emph{holding} and \emph{carrying}, $\mathcal{F}$ decides whether the relation has changed and, if not, merges them.
Edges thus summarize keyframe judgments and do not model how actions unfold.

\subsection{3D Scene}
\label{sec:pointcloud}

A 3D scene, given as a reconstructed mesh, cannot be parsed by the image core directly, and an object seen in several views must become one node (Fig.~\ref{fig:pipeline}, bottom).

\paragraph{View rendering.}
OmniSG renders up to 14 views $\Omega$ that together show every object clearly: six overviews, up to four close-range views towards the scene center (fewer if no valid camera position exists), and four detail views selected greedily so that every surface point is seen clearly by at least one view (Eq.~\ref{eq:detail-views}).
Each view $\omega\in\Omega$ yields an image $I_\omega$ and a map $\pi_\omega$ from pixels to mesh vertices.

\paragraph{Object discovery and lifting.}
$\mathcal{F}$ discovers objects in three rounds, one per view group, each looking for objects missing from the earlier inventory.
It outputs labels only, because boxes given separately in each view are often accurate in some views but off in others.
For each label $l$ found in view $\omega$, every mask $m\in\mathcal{S}(I_\omega,l)$ is lifted to a labeled 3D point set $o=(l,\pi_\omega(m))$, called an observation.

\paragraph{Cross-view fusion.}
The observations of one object must be merged into one instance.
Two observations with the same label are merged if their point sets or bounding boxes overlap strongly; if they nearly coincide in space but differ in label, $\mathcal{F}$ decides from highlighted crops.
Each instance takes its label by a weighted vote, and each 3D point is assigned to one instance, yielding $V$.

\paragraph{Relation inference.}
The candidate set is $P=\{(i,j): s(i,j)\geq 0.5\}$, where the score $s$ combines the closest-point distance and the bounding-box overlap of $v_i$ and $v_j$ (Eq.~\ref{eq:physical}).
Because a fixed overview often shows a pair occluded or too small, each pair receives its own views: among 72 cameras on a sphere around the two instances, the three best-scoring valid views at least $20^\circ$ apart (Eq.~\ref{eq:relation-view}) are tiled into a panel $x_{ij}$ and judged by $\mathcal{F}_{\mathrm{rel}}$ as in Eq.~(\ref{eq:relate}).
Pairs without a valid view fall back to geometric rules such as support, attachment, containment, and proximity.

\subsection{System Interface}
\label{sec:interface}

\begin{figure}[t]
\centering
\includegraphics[width=0.8\columnwidth]{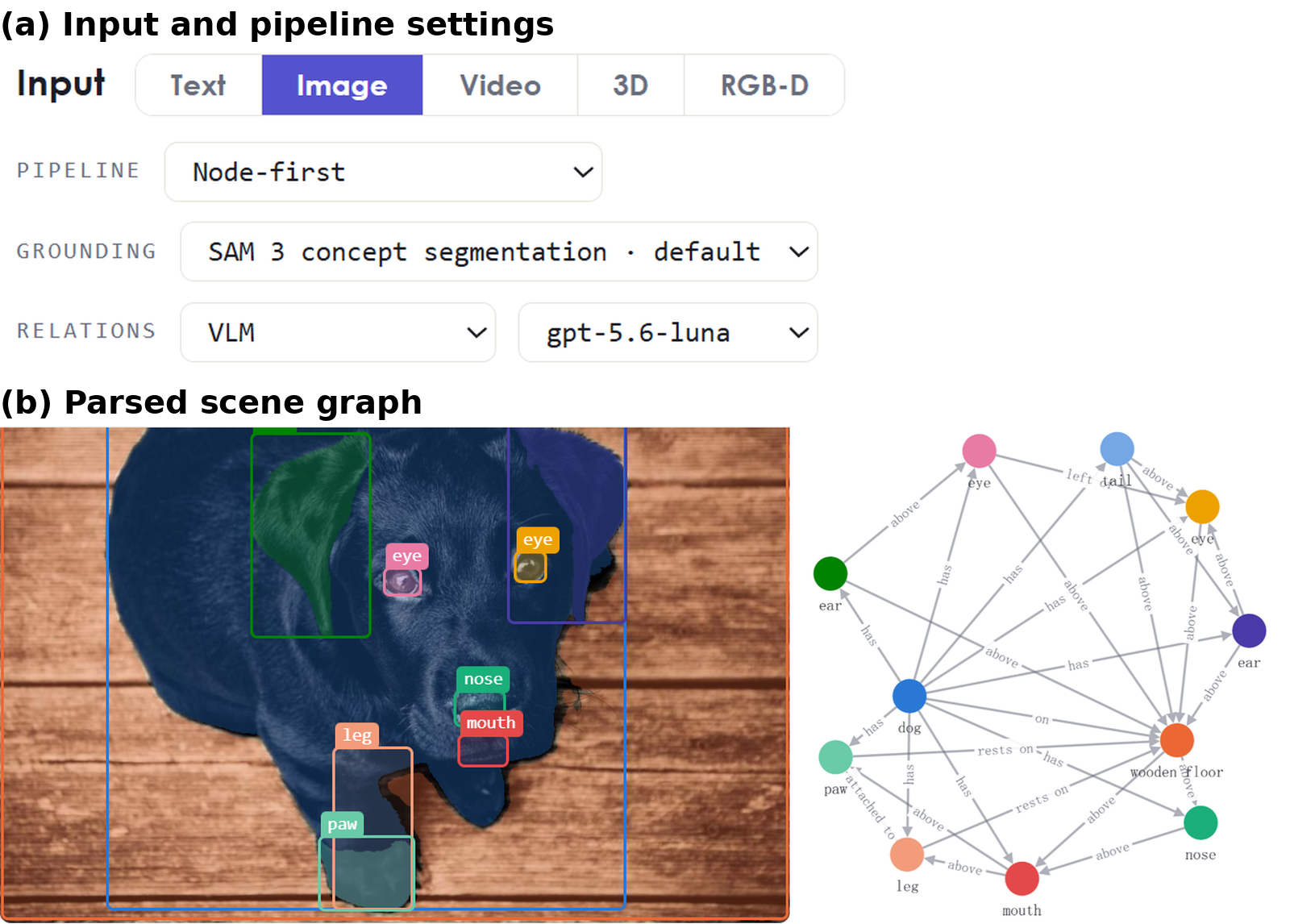}
\caption{Web interface of OmniSG: (a) settings; (b) grounded input (left) and parsed scene graph (right).}
\label{fig:webui}
\end{figure}

To make OmniSG usable as a tool, we also provide a web interface (Fig.~\ref{fig:webui}).
A user provides an input in any modality, selects the pipeline, grounding backend, and VLM, and inspects the parsed scene graph alongside the grounded input.

\section{Evaluation}
\label{sec:evaluation}
\label{sec:protocol}

Scene graph generation is conventionally evaluated using recall-based metrics, which, even in open-vocabulary settings, rely on mapping predictions to a predefined vocabulary through rule-based or semantic matching. 
However, such an evaluation protocol has two fundamental limitations.
First, lexical or semantic agreement with reference annotations does not necessarily reflect the visual correctness. 
For example, snow-covered ground may be annotated as \emph{ground} but correctly predicted as \emph{snow}, yet the object and its associated relations are counted as misses. Conversely, semantic matching may reward incorrect predictions: both \emph{broccoli} and \emph{green pepper} may match the reference label \emph{vegetable}, although only the former is visually correct.
Second, reference annotations are inherently incomplete. VG150, for instance, restricts its vocabulary to 150 object categories and 50 predicates, and annotates only a subset of the scene content. Correct predictions beyond these annotations receive no credit.
Moreover, reference-free semantic similarity metrics~\citep{neau2025relclip} also exhibit limited ability to distinguish visually correct from incorrect predictions (Sec.~\ref{sec:similarity}).

We therefore adopt human evaluation by constructing an additional set of human annotations for the predictions of all evaluated methods on a shared set of images, videos, and 3D scenes.
The detailed annotation procedure is provided in Appendix~\ref{app:annotation}.
In total, we manually judge 10,134 predictions: 4,567 objects and 5,567 relations (Table~\ref{tab:eval-stats}).
Using these annotations, we report precision and the numbers of correct objects, relations, and end-to-end triples, capturing both prediction accuracy and the amount of valid scene information recovered.
Object and relation precision are computed as the fraction of predictions judged correct in their respective categories; end-to-end triple counts are derived from the object and relation judgments.
The specific correctness criteria and counting rules for Table~\ref{tab:vg150_human_eval} are defined below.

\paragraph{Objects.}
A predicted object is correct if its label is correct and its box or mask tightly covers a single object.
A video track must satisfy this on every keyframe in which it appears.
In 3D scenes, the multi-view instance masks of Node-First must cover one complete object, neither a fragment nor several merged objects. Direct outputs only per-view boxes, so its boxes in all views must refer to the same object and fit it tightly.
When several predictions refer to the same object, only the best-fitting one is correct.

\paragraph{Relations.}
Each predicted relation is judged on its own.
It is correct if its subject and object can be identified as two distinct objects and its predicate and direction hold in the scene; for example, \emph{cat has part nose} is correct, whereas \emph{nose part of torso} is not.
Exact localization of the endpoints is not required, since it is already judged at the object level.
Because a pair may have several relations, precision is computed over all predicted relations.

\paragraph{End-to-end triples.}
An end-to-end triple requires both objects and the relation to be correct.
Within each sample, we collect the unordered object pairs connected by predicted relations: a pair with two correct objects is a correct object pair, and it yields one correct triple if at least one of its relations is correct.
Pairs are counted once and summed over samples.

\begin{table}[t]
\centering
\small
\caption{Statistics of the human evaluation. \emph{Runs} counts the method configurations judged, including one object-only ablation each for videos and 3D scenes.}
\label{tab:eval-stats}
\setlength{\tabcolsep}{3.5pt}
\resizebox{\columnwidth}{!}{%
\begin{tabular}{@{}llrrrr@{}}
\toprule
\textbf{Modality} & \textbf{Source} & \textbf{Samples} & \textbf{Runs} & \textbf{Objects} & \textbf{Relations} \\
\midrule
Image & VG150 test & 50 & 5 & 3,471 & 4,371 \\
Video & PVSG val.\ (VidOR) & 10 & 3 & 636 & 904 \\
3D & 3DSSG, ScanNet++ & 5 & 3 & 460 & 292 \\
\midrule
Total & & 65 & 11 & 4,567 & 5,567 \\
\bottomrule
\end{tabular}%
}
\end{table}

\begin{table*}[t]
    \centering
    \caption{Human evaluation on 50 VG150 images, 10 PVSG videos, and five 3D scenes. A video track counts as one object. Node-First is the default setting of OmniSG; the indented rows are its object-discovery ablations, for which only objects are judged. For each modality, the best result among the full methods is in bold.}
    \label{tab:vg150_human_eval}
    \resizebox{\textwidth}{!}{%
    \begin{tabular}{lrrrrrrrr}
        \toprule
& \multicolumn{3}{c}{\textbf{Object}} & \multicolumn{3}{c}{\textbf{Relation}} & \multicolumn{2}{c}{\textbf{End-to-End}} \\
        \cmidrule(lr){2-4}
        \cmidrule(lr){5-7}
        \cmidrule(lr){8-9}
\textbf{Method} & \textbf{Predicted} & \textbf{Correct} & \textbf{Precision (\%)} & \textbf{Predicted} & \textbf{Correct} & \textbf{Precision (\%)} & \textbf{Correct Obj.\ Pairs} & \textbf{Correct Triples} \\
        \midrule
        \rowcolor[gray]{0.92}
        \multicolumn{9}{l}{\textit{Image evaluation (50 VG150 images)}} \\
        Direct
            & 602 & 510 & 84.72 & 603   & 478 & 79.27 & 489   & 464 \\
        Triple-First (VLM)
            & 577 & 473 & 81.98 & 588   & 457 & 77.72 & 502   & 445 \\
        Triple-First (SAM3)
            & 555 & 506 & \textbf{91.17} & 591   & 485 & \textbf{82.06} & 527   & 470 \\
        Node-First (VLM)
            & 875 & 506 & 57.83 & 1,273 & \textbf{900} & 70.70 & 502   & 430 \\
        Node-First (SAM3)
            & 862 & \textbf{751} & 87.12 & 1,316 & 868 & 65.96 & \textbf{1,092} & \textbf{865} \\
        \midrule
        \rowcolor[gray]{0.92}
        \multicolumn{9}{l}{\textit{Video evaluation (10 videos)}} \\
        Direct
            & 84  & 76  & \textbf{90.48} & 92  & 77  & \textbf{83.70} & 64  & 59 \\
        Node-First (SAM3)
            & 373 & \textbf{301} & 80.70 & 812 & \textbf{494} & 60.84 & \textbf{544} & \textbf{380} \\
        \quad\textit{w/o supplementary discovery}
            & 179 & 141 & 78.77 & --  & --  & --    & --  & -- \\
        \midrule
        \rowcolor[gray]{0.92}
        \multicolumn{9}{l}{\textit{3D evaluation (5 scenes)}} \\
        Direct
            & 64  & 3   & 4.69  & 83  & 42 & 50.60 & 1  & 1 \\
        Node-First (SAM3)
            & 211 & \textbf{152} & \textbf{72.04} & 209 & \textbf{124} & \textbf{59.33} & \textbf{84} & \textbf{55} \\
        \quad\textit{w/o close-range and detail views}
            & 185 & 128 & 69.19 & --  & --  & --    & -- & -- \\
        \bottomrule
    \end{tabular}%
    }
\end{table*}

\section{Experiments}
\label{sec:experiments}

\subsection{Setup}
\label{sec:setup}

\paragraph{Data.}
All methods are evaluated on the same samples: 50 images drawn at random from the VG150 test split; 10 videos from the VidOR subset of the PVSG validation split, lasting 19-90\,s and processed at 5\,fps; and five 3D scenes, three from 3DSSG (3RScan) and two from ScanNet++ \citep{yeshwanth2023scannetpp}, stratified by room type.
The two 3D datasets differ in reconstruction quality: 3DSSG meshes are blurry and fragmented, whereas ScanNet++ meshes are high-fidelity.
Appendix~\ref{app:samples} gives the sampling details and sample IDs.

\paragraph{Baselines.}
We compare OmniSG with two common ways of generating scene graphs with a VLM.
\emph{Direct} calls the VLM once per sample to output objects, boxes, and relations; on videos and 3D scenes, it receives the same keyframes and rendered views as OmniSG and outputs a box wherever an object is visible.
\emph{Triple-First} generates triples in one pass, then grounds their objects, and finally refines each relation on a crop of the object pair.
\emph{Node-First} is the default setting of OmniSG (Sec.~\ref{sec:method}).
Triple-First and Node-First each have two grounding variants: VLM boxes only (VLM), or SAM3 prompted with the label text (SAM3).
Since all modalities share the image core, Triple-First and the VLM variants are compared on images only.
On videos and 3D scenes, we evaluate Node-First (SAM3) and ablate its object discovery by disabling supplementary discovery on video keyframes and removing the close-range and detail views of 3D scenes (Sec.~\ref{sec:ablation}).
Details are in Appendices~\ref{app:baselines} and~\ref{app:ablation}.

\paragraph{Implementation details.}
All methods use the same VLM (\texttt{gpt-5.6-luna}, low reasoning effort) and the official SAM3 weights.
The thresholds and weights of OmniSG were set manually by inspecting outputs on development data disjoint from the evaluation samples (GQA200 training images, PVSG test videos, and 3DSSG training scenes; ScanNet++ is used only for evaluation) and frozen before evaluation.
Appendix~\ref{app:implementation} lists all parameters.

\begin{figure}[!t]
\centering
\includegraphics[width=0.9\columnwidth]{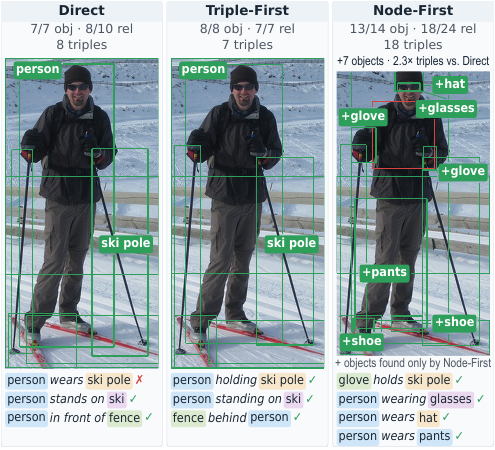}
\caption{Outputs of the three methods on one VG150 image. The top of each panel gives the object, relation, and end-to-end triple counts of the method on this image; green and red boxes mark objects judged correct and incorrect, and $+$ marks objects found only by Node-First; below each photo are selected relations with their human judgments.}
\label{fig:case-study}
\vspace{-2mm}
\end{figure}

\subsection{Main Results}
\label{sec:main}
\label{sec:cross-modal}

We conduct experiments to analyze coverage, precision, instance grounding, and modality, as shown in Table~\ref{tab:vg150_human_eval}.

\paragraph{Coverage.}
Node-First (SAM3) finds the most correct end-to-end triples in every modality: 865 on images, against 470 for Triple-First (SAM3) and 464 for Direct; 380 against 59 on videos; and 55 against 1 on 3D scenes.
The gain originates in the nodes.
One-pass generation reports only the salient objects, about 12 per image and 8 per video for Direct, whereas exhaustive discovery yields 751 correct objects on images (510 for Direct) and 301 correct tracks on videos (76), and every additional object brings new candidate pairs.

These additional nodes include not only overlooked instances of VG150 categories, such as gloves and hats, but also objects beyond its fixed vocabulary, such as the broccoli in Fig.~\ref{fig:annotation-examples}(h) and the saddle in Fig.~\ref{fig:failure-small}(a). Their relations are relevant to visual questions about clothing, held objects, and food \citep{hudson2019gqa}.

\paragraph{Case study.}
Figure~\ref{fig:case-study} illustrates this difference on one image.
Direct and Triple-First report only the most salient objects.
Node-First discovers objects independently of relations and grounds them with SAM3, so that small objects such as gloves and glasses also become nodes; judging relations pair by pair then yields more specific relations, such as \emph{glove holds ski pole}.
Over all 50 images, Node-First (SAM3) finds 1.5 times as many correct objects and 1.8 times as many correct triples as Triple-First (SAM3).

\paragraph{Precision.}
Broader coverage costs relation precision: 65.96\% for Node-First (SAM3) against 82.06\% for Triple-First (SAM3) on images, and 60.84\% against 83.70\% for Direct on videos.
Part of the gap comes from small objects and parts, such as noses and small bottles: relations with a small endpoint are 56.3\% correct, against 69.3\% for the others (Appendix~\ref{app:small-objects}).
Errors also concentrate in predicates that require judging contact or attachment: among the frequent predicates of Node-First (VLM), \emph{touching} (51.9\%), \emph{part of} (52.3\%), \emph{supports} (61.3\%), and \emph{on} (62.5\%) are the least precise, whereas \emph{wears} and \emph{behind} exceed 83\% (Table~\ref{tab:relclip-predicate}).
The remaining gap likely reflects the harder pairs that Node-First judges beyond the salient relations reported in one pass.
Even so, it finds about 1.8 times as many correct image relations as Triple-First (SAM3) and Direct (868 against 485 and 478).

\paragraph{Instance grounding.}
3D scenes isolate the role of grounded instances.
Direct recognizes the objects (61 of its 64 labels are correct), but it predicts boxes in each view separately; for 50 objects, the boxes are accurate in some views but off in others, so only 3 objects are correct (4.69\%).
An end-to-end triple needs two correct objects, so with 3 correct objects, Direct has one correct pair and a single correct triple, against 55 for Node-First (SAM3).
Its relation precision (50.60\%) is much closer to that of Node-First (SAM3) (59.33\%), since relations only require identifiable endpoints.
The gap therefore lies mainly in the instances, and fusing masks across views raises object precision to 72.04\%.
Of its 209 relations, 34 come from the geometric rules.

\paragraph{Across modalities.}
The precision of Node-First (SAM3) declines from images to videos to 3D scenes: from 87.12\% to 80.70\% to 72.04\% for objects, and from 65.96\% to 60.84\% to 59.33\% for relations.
Two factors may contribute: the criteria become stricter, since a track must be correct on every keyframe and a 3D instance must be complete, and the inputs become harder, since 3D results depend on reconstruction quality (Sec.~\ref{sec:failure}).
As the modalities use different datasets, the two factors cannot be separated here.

\subsection{Ablations}
\label{sec:ablation}
\label{sec:sam3-effect}

We next examine how object discovery and grounding contribute to OmniSG's performance.
Results are reported in Table~\ref{tab:vg150_human_eval}, with detailed settings in Appendix~\ref{app:ablation}.

\paragraph{Effect of object discovery.}
Objects overlooked in initial observations may be discovered in subsequent video frames or additional viewpoints of a 3D scene.
To assess the benefit of exploiting these observations, we disable keyframe-level object discovery (\emph{w/o supplementary discovery}) in videos and restrict object discovery to the six overview views in 3D scenes.
As demonstrated in Table~\ref{tab:vg150_human_eval}, the number of correct objects decreases from 301 to 141 in videos and from 152 to 128 in 3D scenes, accompanied by a decrease in object precision in both settings.
These results demonstrate the importance of exploiting additional temporal and spatial observations for comprehensive object discovery.

\paragraph{Effect of object grounding.}
Broader object coverage is useful only if the discovered instances can be reliably grounded.
We compare VLM-based box localization with SAM3-based grounding for Node-First and Triple-First on images.
For Node-First, SAM3 improves object precision from 57.83\% to 87.12\% and nearly doubles the number of correct end-to-end triples (430 to 865), despite a slight decrease in correct relations (900 to 868).
Triple-First exhibits smaller gains in object precision (81.98\% to 91.17\%) and correct triples (445 to 470).
These results indicate that accurate grounding is particularly important for Node-First to capitalize on its broader object coverage.
As the grounding variants are independent runs, the observed differences also reflect variation in VLM predictions (Sec.~\ref{sec:failure}).

\begin{table}[!t]
\centering
\small
\caption{Image-text similarity as a filter for incorrect predictions of Node-First (VLM) on 50 VG150 images. Object correctness is assessed by label only. \emph{Keep 90\%}: the highest threshold that keeps 90\% of correct items. \emph{Cross-validation (CV)}: the threshold maximizing Youden's $J$, selected by image-level 5-fold cross-validation.}
\label{tab:similarity-summary}
\setlength{\tabcolsep}{3pt}
\newcommand{\SumHead}[1]{\begin{tabular}[b]{@{}c@{}}\bfseries #1\end{tabular}}
\resizebox{\columnwidth}{!}{%
\begin{tabular}{llcccccc}
\toprule
& & & & & \textbf{Keep 90\%} & \multicolumn{2}{c}{\textbf{CV}} \\
\cmidrule(lr){6-6} \cmidrule(lr){7-8}
\textbf{Level} & \textbf{Score} & \SumHead{Correct /\\incorrect} & \textbf{AUROC} & \SumHead{Max\\$J$} & \SumHead{Incorrect\\rem.\ (\%)} & \SumHead{Correct\\kept (\%)} & \SumHead{$\Delta$Prec.\\(pp)} \\
\midrule
Object    & SigLIP2      & 760 / 93  & 0.626 & 0.217 & 15.1 & 42.9 & +4.2 \\
Relation & RelCLIPScore & 900 / 373 & 0.523 & 0.072 & 8.6  & 26.5 & +3.4 \\
\bottomrule
\end{tabular}%
}
\end{table}

\subsection{On the Necessity of Human Evaluation}
\label{sec:similarity}

We further examine the necessity of human evaluation using our newly annotated predictions. 
Specifically, we investigate whether reference-free similarity metrics can reliably assess the quality of scene graph predictions and serve as an alternative to human judgments.
Technically, we evaluate object predictions with SigLIP2~\citep{tschannen2025siglip2} and relation predictions with RelCLIPScore~\citep{neau2025relclip} on the 50 VG150 images.
For objects, we consider label correctness independently of localization accuracy.
As shown in Table~\ref{tab:similarity-summary}, both scores exhibit limited discriminative ability, with AUROC values of 0.626 for objects and 0.523 for relations.
When retaining 90\% of correct predictions, similarity-based filtering removes only 15.1\% of incorrect objects and 8.6\% of incorrect relations.
Thresholds selected through cross-validation yield marginal precision gains while discarding the majority of correct predictions.
These findings reveal a further limitation of existing evaluation metrics: even without relying on reference annotations, image-text similarity does not reliably reflect prediction correctness.
This provides empirical support for our human evaluation protocol, which assesses predictions directly against visual observations rather than relying on annotation matching or embedding similarity.

\subsection{Limitations}
\label{sec:failure}

\paragraph{Coverage-precision trade-off.}
The broader coverage of OmniSG comes with a trade-off in relation precision, which remains at 65.96\%, 60.84\%, and 59.33\% on images, videos, and 3D scenes, respectively.
On images and videos, relation precision is lower than that of one-pass generation (Sec.~\ref{sec:main}).
Precision-sensitive applications may therefore require additional relation verification.

\paragraph{Dependence on input quality.}
Scene graph generation from reconstructed 3D scenes is sensitive to reconstruction quality.
Blurry surfaces, fragmented geometry, and missing regions in 3D meshes can obscure object identities and spatial relations in rendered views (Appendix~\ref{app:examples}).

\paragraph{Evaluation limitations.}
The cost of human evaluation limits our experiments to 50 images, 10 videos, and five 3D scenes, with particularly limited evidence in the video and 3D settings.
Moreover, each configuration is evaluated in a single run despite variability in VLM outputs: the initial object discoveries of the two Node-First variants differ on 37 of the 50 images under identical prompts.
The use of a different evaluation protocol also limits direct comparison with published recall-based results.

\section{Conclusion}
\label{sec:conclusion}

We presented OmniSG, a training-free parser that produces grounded, open-vocabulary scene graphs for images, videos, and 3D scenes.
Its Node-First parsing discovers and grounds object instances before predicting their relations, and extends one image core to videos and 3D scenes through instance association.
Under human evaluation, OmniSG finds the most correct end-to-end triples in all three modalities, at the cost of lower relation precision than one-pass generation on images and videos; this gain depends on precise grounding.
Image-text similarity scores cannot identify incorrect predictions, so evaluating open-vocabulary scene graphs still requires human judgment.
Future work includes verifying relations to raise precision and scaling up the evaluation.


\bibliography{omnisg}


\appendix
\makeatletter\setlength{\@fptop}{0pt}\setlength{\@dblfptop}{0pt}\makeatother
\setcounter{dbltopnumber}{3}\renewcommand{\dbltopfraction}{0.85}\renewcommand{\dblfloatpagefraction}{0.8}\setcounter{topnumber}{3}\renewcommand{\topfraction}{0.85}\renewcommand{\floatpagefraction}{0.8}

\section{Implementation Details}
\label{app:implementation}

\subsection{Models and Common Settings}
All VLM calls use \texttt{gpt-5.6-luna} with low reasoning effort; the model does not accept a fixed temperature, so none is set. Every call must return strict JSON and is retried once if parsing fails (twice for relation judgment). Boxes returned by the VLM use normalized $[0,1000]$ $xyxy$ coordinates and are converted to pixels. SAM3 uses the official weights, and videos use the SAM2.1 Hiera-Large video predictor.

\subsection{Image}
\label{app:impl-image}
Table~\ref{tab:app-image} lists the parameters of the image pipeline (Algorithm~\ref{alg:node-first}). Graph assembly applies the following rules: inverse predicates are rewritten in a canonical direction (\emph{right of} $\rightarrow$ \emph{left of}; \emph{below}, \emph{under}, \emph{beneath} $\rightarrow$ \emph{above}); subjects and objects of symmetric predicates are ordered by node ID; \emph{left of} and \emph{above} relations that contradict the box centers are reversed, and overlap-type predicates between disjoint boxes are removed; duplicate triples are dropped; and for each unordered pair only the direction with the higher confidence is kept, with all its predicates.

\begin{table*}[!t]
\centering
\small
\caption{Parameters of the image Node-First pipeline. Areas are relative to the image; distances are relative to the image diagonal.}
\label{tab:app-image}
\begin{tabular}{@{}p{0.2\textwidth}p{0.25\textwidth}p{0.49\textwidth}@{}}
\toprule
\textbf{Module} & \textbf{Parameter} & \textbf{Value} \\
\midrule
Grounding & same-label collision & IoU $\ge 0.8$, or containment $\ge 0.9$ and center distance $\le 0.04$ \\
Refinement & adopt a corrected box & confidence $\ge 0.75$ \\
 & small objects & area $\le 0.5\%$; refined on a $\sim$4$\times$ zoomed crop of $\sim$1,024 px \\
Supplementary discovery & rounds & 2 for images, 1 for video keyframes \\
 & audit views per round & full image and $2\times2$ tiles with 15\% overlap \\
 & new candidates & at most 12 per round; discovery confidence $\ge 0.35$; grounding $\ge 0.65$ \\
SAM3 matching & prompt & label text only (no boxes) \\
 & instance score & $\ge 0.5$ \\
 & identical masks across labels & merged if box IoU $\ge 0.95$ and mask IoU $\ge 0.95$ \\
 & object--instance matching & same label and box IoU $\ge 0.3$; global one-to-one assignment maximizing the number of matches, then IoU \\
 & accepted without VLM check & IoU $\ge 0.7$ and at least 0.1 above the second-best instance \\
 & VLM check & at most 4 panels per call; box adopted at confidence $\ge 0.75$ \\
 & collision guard & revert if two same-label objects reach IoU $\ge 0.8$ \\
Deduplication & trigger / delete & box IoU $\ge 0.8$ (any label) / confidence $\ge 0.8$; at most 4 pairs per call \\
Candidate pairs & rules & overlapping or containing boxes; 2 nearest neighbors; 3 for persons and for small objects (area $\le 1\%$) \\
Relation panels & crop and size & union box enlarged by 20\%; $768\times768$ \\
 & batching & at most 4 panels per call (2 if an object has area $\le 0.5\%$); union-center distance $\le 0.2$ ($\le 0.3$ if pairs share an object or overlap $\ge 0.1$) \\
\bottomrule
\end{tabular}
\end{table*}

\subsection{Video}
\label{app:impl-video}
The association score of Eq.~(\ref{eq:assoc-main}) between an instance $d$ and an active track $t$ is instantiated as
\begin{equation}
    \begin{array}{r@{\;}l}
    s(d,t) = & 0.6\,\mathrm{IoU}(b_d,\hat b_t) + 0.3\max\!\Big(0,1-{\displaystyle\frac{\delta_{dt}}{0.2}}\Big)\\[6pt]
             & {}+ 0.1\,\mathbf{1}[l_d=l_t],
    \end{array}
    \label{eq:association}
\end{equation}
where $\hat b_t$ is the box of track $t$ propagated to the current frame, $\delta_{dt}$ is the distance between the box centers divided by the image diagonal, and $l_t$ is the majority label of the track. Pairs with $\delta_{dt}>0.2$ or $s<0.35$ cannot be matched; leaving an instance unmatched is an explicit option, and a match whose removal lowers the total score by less than 0.05 is considered ambiguous and dropped. The time span of each edge is finally intersected with the visible spans of its two endpoints.
Table~\ref{tab:app-video} lists the video parameters. Keyframes are sampled from candidate frames at 2\,fps: a frame's change is the mean absolute difference between consecutive $64\times64$ grayscale frames, its importance is this change plus 0.5 times the mean change, and keyframes are taken at equal quantiles of the cumulative importance, including the first frame.

\begin{table}[!t]
\centering
\small
\caption{Parameters of the video branch ($T$: duration).}
\label{tab:app-video}
\resizebox{\columnwidth}{!}{%
\begin{tabular}{@{}ll@{}}
\toprule
\textbf{Parameter} & \textbf{Value} \\
\midrule
Number of keyframes & $\mathrm{clamp}(\lceil T/8\,\mathrm{s}\rceil, 4, 40)$ \\
Association score & Eq.~(\ref{eq:association}) \\
Association limits & $\delta \le 0.2$, $s \ge 0.35$, ambiguity margin 0.05 \\
Track deactivation & after 3 consecutive unmatched keyframes \\
SAM2.1 propagation & every frame; re-anchor if IoU $< 0.2$ \\
Track truncation & 3 keyframes after the last match \\
Temporal aggregation & gap tolerance of 1 keyframe \\
\bottomrule
\end{tabular}%
}
\end{table}

\subsection{3D Scene}
\label{app:impl-pc}
Table~\ref{tab:app-pc} lists the 3D parameters.

\begin{table*}[!t]
\centering
\small
\caption{Parameters of the 3D branch. $D$ denotes the scene diagonal.}
\label{tab:app-pc}
\begin{tabular}{@{}p{0.17\textwidth}p{0.2\textwidth}p{0.57\textwidth}@{}}
\toprule
\textbf{Module} & \textbf{Parameter} & \textbf{Value} \\
\midrule
Overview views & cameras & 4 at azimuths 0/90/180/270$^\circ$, elevation 58$^\circ$, distance $0.9D$; one ceiling-up view (FOV 90$^\circ$) and one top-down view (FOV 60$^\circ$) \\
Close-range views & cameras & 4 directions at distance $0.3D$ toward the robust scene center (1--99\% quantiles) \\
 & checks & inside the scene bounds; $\ge 0.15$\,m from surfaces; $\ge 75\%$ of 16 horizontal rays hit the mesh; 0.5\,m free ahead; else moved up to 80\% toward the target or dropped \\
Detail views & candidates & 0.5\,m grid; heights 1.2/1.6\,m; azimuth every 45$^\circ$; pitch $-20$/0/20$^\circ$; at most 1,000 \\
 & selection & 4 views, greedy maximization of Eq.~(\ref{eq:detail-views}) over 50,000 area-uniform surface samples \\
Rendering & & $768\times768$ RGB with a per-pixel vertex index map \\
SAM3 & per view and label & text prompt only; score $\ge 0.35$; at most 12 instances; masks covering $> 85\%$ of the image are dropped \\
Cross-view fusion & automatic merge & same label and (point overlap $\ge 0.25$, or box IoU $\ge 0.2$ and centers within $0.15D$ of each other) \\
 & VLM check & center distance $\le 0.05D$ and (point overlap $\ge 0.6$ or box IoU $\ge 0.4$); at most 4 pairs per call; merged at confidence $\ge 0.75$ \\
 & label vote weight & confidence $\times \max(\mbox{mask score}, 0.25) \times \min(\sqrt{\#\mbox{points}}, 12)$ \\
 & point ownership & instances in order of decreasing confidence, then increasing size; single-observation instances left with $< 10$ points or $< 20\%$ of their points are dropped \\
Physical score & Eq.~(\ref{eq:physical}) & $\sigma_{ij} = \max(0.5\times\mbox{sum of box diagonals}, 0.1\,\mathrm{m})$; pairs with $s \ge 0.5$ that are among the 4 best pairs of at least one of their objects \\
Relation views & candidates & 72: distance 1.5 and 2.5 times the radius of the joint bounding sphere; elevation 15/30/45$^\circ$; azimuth every 30$^\circ$; pulled inside if needed \\
 & acceptance & $\ge 80\%$ of the smaller and $\ge 30\%$ of the larger object in the frame; each object $\ge 40\%$ unoccluded and $\ge 150$ visible pixels \\
 & selection & Eq.~(\ref{eq:relation-view}); the 3 best views at least 20$^\circ$ apart \\
Relation judgment & batch & 6 pairs per call; panels of $1536\times640$ \\
\bottomrule
\end{tabular}
\end{table*}

\emph{Detail views.} Candidate cameras $\mathcal{C}$ are placed on an indoor grid. For each surface point $p$ in a uniform sample $\mathcal{P}$, let $q(p,v)$ be its observation quality in view $v$ (defined below), which is 0 if $p$ is not visible. The four detail views are
\begin{equation}
    S^{*} = \mathop{\mathrm{arg\,max}}\limits_{S\subseteq\mathcal{C},\,|S|=4}\ \sum_{p\in\mathcal{P}} \max_{v\in S} q(p,v),
    \label{eq:detail-views}
\end{equation}
so that every surface point is seen clearly by at least one view; we solve this greedily. The observation quality is defined as follows. Let $c$ be the camera position, $f$ its optical axis, $W=768$ the image width, and $f_{\mathrm{px}} = W/(2\tan(\mathrm{FOV}/2))$ with $\mathrm{FOV}=60^\circ$. For a surface point $p$ with normal $n_p$, let $d=p-c$, $r=\|d\|$, and $\cos\varphi = d\cdot f/r$. Then
\[
\begin{array}{r@{\;}l}
\alpha(p,v) &= \mathrm{clip}\big(|n_p\cdot(-d/r)|,0,1\big),\\[2pt]
D(p,v) &= f_{\mathrm{px}}^2\,\alpha / (r^2\cos^3\varphi),\\[2pt]
\rho(p,v) &= \mathrm{clip}\big((D-1000)/9000,\,0,\,1\big),\\[2pt]
q(p,v) &= \rho\,\alpha \ \mbox{if $p$ is visible, else } 0,
\end{array}
\]
where $D$ is the perspective pixel density in px/m$^2$. The incidence term uses the absolute value, so the normal orientation does not matter. 

\emph{Relation candidates and views.} Pairs are scored by
\begin{equation}
    \begin{array}{r@{\;}l}
    s(i,j) = & 0.5\,e^{-d_{ij}/\sigma_{ij}} + 0.2\max(\mathrm{IoU}_{ij},\mathrm{Cont}_{ij})\\[4pt]
             & {}+ 0.3\,e^{-d_{ij}/0.05\,\mathrm{m}},
    \end{array}
    \label{eq:physical}
\end{equation}
where $d_{ij}$ is the closest-point distance between the two point sets, $\sigma_{ij}$ reflects the size of the two objects, and $\mathrm{IoU}_{ij}$ and $\mathrm{Cont}_{ij}$ are the IoU and containment of their axis-aligned boxes. Pairs with $s\ge0.5$ are kept if they are among the four highest-scoring pairs of at least one of their objects. A relation view is accepted if at least 80\% of the points of the smaller object and 30\% of the larger one lie in the frame, so that small objects can be framed together with walls or floors; if each object is at least 40\% unoccluded; and if each covers at least 150 visible pixels. Such views are scored by
\begin{equation}
    s(v) = 0.5\min(\mathrm{vis}_i,\mathrm{vis}_j) + 0.3\,A(v) + 0.2\,C(v),
    \label{eq:relation-view}
\end{equation}
where $\mathrm{vis}$ is the unoccluded fraction of an object, $A$ is a projected-area term, and $C$ measures how well the two objects are centered.

Candidate pairs without any accepted relation view are handled by geometric rules in the style of 3DSSG: support (footprint overlap and vertical contact), \emph{attached to} for wall-like instances, \emph{inside}, \emph{close by}, and comparisons of size, height, and position between objects on the same support. Each directed triple keeps only its most confident prediction.

\section{Human Evaluation Guidelines}
\label{app:annotation}

\subsection{Procedure}
Every prediction of every method is judged individually on the same samples and with the same criteria. Each prediction is labeled either correct or incorrect, and predictions that cannot be confirmed are not counted as correct. Each prediction is labeled by one annotator and reviewed by a second person; the reviewed labels are final. Relations are judged with one lenient criterion for all modalities and methods.

\subsection{Objects}
A predicted object is correct only if it passes three checks: (1) \emph{existence}, the object is present in the scene; (2) \emph{category}, the predicted label is correct; and (3) \emph{localization}, the box or mask tightly covers one object (Fig.~\ref{fig:annotation-examples}d, e, and h).

In images, we inspect the predicted box and also the mask for the SAM3 variants. In videos, an object track is judged on every keyframe in which it appears and is correct only if it is correct on all of them. In 3D scenes, the multi-view instance masks of Node-First must cover one complete object, neither a fragment nor several merged objects. Direct outputs only per-view boxes, so its boxes in all views must refer to the same object and fit it tightly.

When several predictions refer to the same physical object, regardless of their labels, only the best-fitting one is correct, and the others are incorrect.

\subsection{Relations}
\begin{figure*}[!t]
\centering
\includegraphics[width=0.85\textwidth]{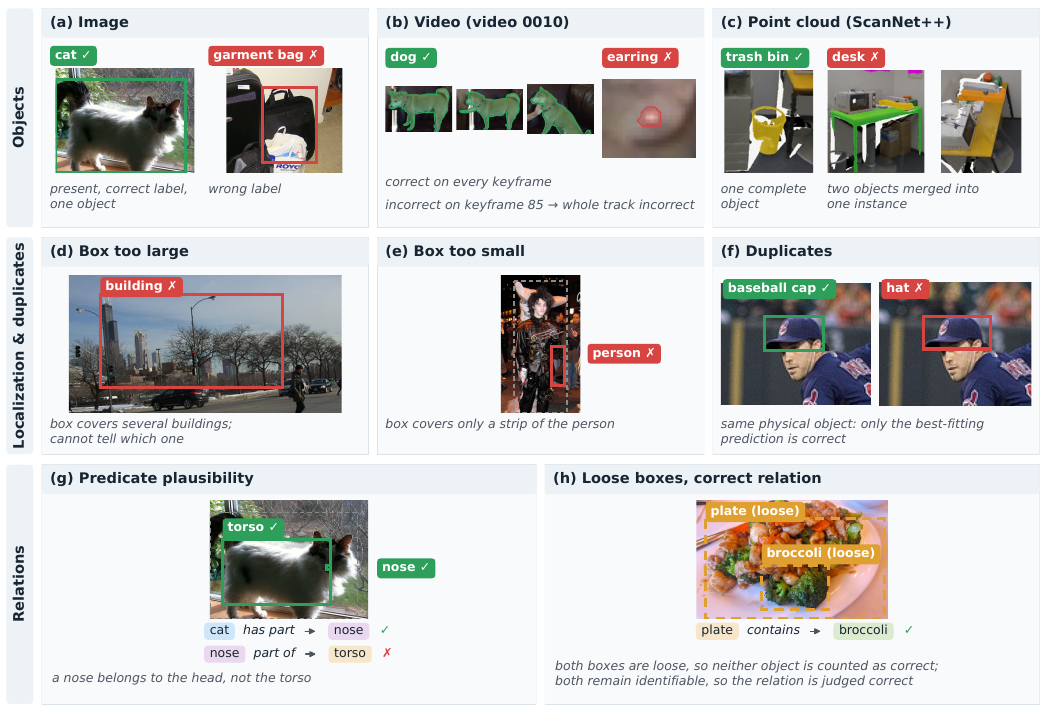}
\caption{Examples from the human evaluation. (a)--(c) A correct and an incorrect object for each modality; in videos, a track that is incorrect on any keyframe is incorrect as a whole. (d, e) Boxes that are too large or too small to tell which object is meant. (f) When several predictions refer to the same object, only the best-fitting one is correct. (g) Predicates must be plausible: \emph{cat has part nose} is correct, whereas \emph{nose part of torso} is not. (h) Both boxes are loose, so neither object is counted as correct, but both objects remain identifiable, so the relation is judged correct.}
\label{fig:annotation-examples}
\end{figure*}

Each predicted relation is judged on its own and is correct if two conditions hold. First, its subject and object can be identified as two distinct objects. Exact localization is not required, since it is already judged at the object level: a slightly loose box is acceptable as long as it is clear which object is meant. Second, its predicate and direction are correct and plausible in the scene: \emph{cat has part nose} is correct, whereas \emph{nose part of torso} is not, because the nose belongs to the head (Fig.~\ref{fig:annotation-examples}g). A relation asserted between two objects that are not actually related is incorrect. An object pair may have several correct relations, and the denominator is the number of predicted relations. In videos, a relation is correct only if it holds on every keyframe within its time span.

\subsection{End-to-End Triples}
End-to-end triples are not annotated separately but computed from the object and relation labels. Within each sample, unordered object pairs are counted once. A pair is a correct object pair if both endpoints are correct objects, and it yields one correct triple if at least one of its relations is correct.

\section{Experimental Details}
\label{app:exp-details}

\subsection{Evaluation Samples}
\label{app:samples}
\emph{Images.} We shuffle the official VG150 test split with seed 42 and take the first 50 images after removing exact and near duplicates (SHA-256 and dHash).

\emph{Videos.} We use 10 videos from the VidOR subset of the PVSG validation split. Because the memory required for SAM2.1 tracking grows with video length, we use videos of at most 100\,s under our computational resources. Four videos are drawn at random with seed 42. The other six are the six videos with the lowest camera-shake score among the 23 VidOR videos of at most 60\,s in the validation split. We choose videos with little camera shake because strongly shaking videos contain heavy motion blur, which makes it difficult for annotators to judge tracks keyframe by keyframe and makes the annotations unreliable. The shake score uses no annotations: ORB features and RANSAC estimate a similarity transform between consecutive frames to obtain the camera trajectory, a 1\,s moving average removes the smooth motion, and the score is the root mean square of the residual. All methods use the same 10 videos.

\emph{3D scenes.} We use three 3DSSG (3RScan) scenes and two ScanNet++ scenes, pre-selected with seed 42 and stratified by room type. Table~\ref{tab:samples} lists all sample IDs.

\begin{table*}[t]
\centering
\footnotesize
\caption{IDs of the evaluation samples.}
\label{tab:samples}
\begin{tabular}{@{}lp{0.76\textwidth}@{}}
\toprule
\textbf{Samples} & \textbf{IDs} \\
\midrule
VG150 images (50) & \raggedright\texttt{2315981, 2316928, 2317168, 2318192, 2319701, 2320565, 2321081, 2321093, 2321229, 2321643, 2322295, 2323175, 2324178, 2324353, 2324897, 2326197, 2327490, 2328281, 2328481, 2328908, 2329838, 2331029, 2331265, 2331277, 2332202, 2332212, 2333115, 2333684, 2333878, 2334056, 2334531, 2335930, 2336423, 2336426, 2336653, 2337092, 2338713, 2340454, 2342174, 2342785, 2342851, 2343652, 2412215, 2413013, 2413330, 2414682, 2415451, 2417420, 2417919, 2417941}\tabularnewline
\addlinespace
PVSG videos, random (4) & \raggedright\texttt{0027\_4571353789, 1005\_7031128593, 1017\_3056841458, 1021\_4278168115}\tabularnewline
PVSG videos, low shake (6) & \raggedright\texttt{0010\_8610561401, 1007\_6631583821, 1011\_4633647136, 1012\_4024008346, 1020\_2471845614, 1164\_6895784766}\tabularnewline
\addlinespace
3DSSG scenes (3) & \raggedright\texttt{10b17940-3938-2467-8a7a-958300ba83d3, 4a9a43d2-7736-2874-874d-d0fad0570e19, ba6fdaaa-a4c1-2dca-8163-a52b18bf6b64}\tabularnewline
ScanNet++ scenes (2) & \raggedright\texttt{45b0dac5e3, 5ee7c22ba0}\tabularnewline
\bottomrule
\end{tabular}
\end{table*}

\subsection{Baselines}
\label{app:baselines}
\emph{Direct} calls the VLM once per sample and outputs objects (name, category, attributes, and a box in $[0,1000]$ coordinates) together with relations; relations that refer to undeclared objects are discarded. For videos and 3D scenes, it receives the same keyframes and the same rendered views as OmniSG and outputs a box on each keyframe or view in which an object is visible. \emph{Triple-First (VLM)} first outputs triples (objects and relations, without boxes) in one VLM call, removes redundancy with rules (synonymous predicates are normalized; duplicate and inverse relations are removed), grounds each object with a separate VLM call (a box and a representative point), and finally refines each relation on a zoomed crop of the union of its two objects. \emph{Triple-First (SAM3)} replaces the grounding step: SAM3 is prompted with each category name; when a category has several instances, they are matched to the coarse VLM boxes greedily by IoU, and objects that SAM3 does not find keep their VLM boxes.

\subsection{Ablation Settings}
\label{app:ablation}

\emph{Videos: supplementary discovery.} The full version runs the main discovery and one round of supplementary discovery on each keyframe; the ablation sets the number of supplementary rounds to 0 and keeps all other settings.

\emph{3D scenes: discovery views.} The ablation discovers objects only from the first group of 6 views, namely the four oblique overviews and the views looking up at the ceiling and down at the floor, without the close-range and detail views; the selection of relation views is unchanged. Table~\ref{tab:app-ablation-pc} gives the results per dataset.

\begin{table}[!htb]
\centering
\small
\caption{Object results of the 3D discovery-view ablation per dataset (predicted / correct / precision).}
\label{tab:app-ablation-pc}
\begin{tabular}{@{}lcc@{}}
\toprule
\textbf{Dataset} & \textbf{Full (up to 14 views)} & \textbf{6 views} \\
\midrule
3DSSG     & 135 / 96 / 71.11\% & 113 / 81 / 71.68\% \\
ScanNet++ & 76 / 56 / 73.68\%  & 72 / 47 / 65.28\% \\
\bottomrule
\end{tabular}
\end{table}

\begin{figure}[!t]
\centering
\includegraphics[width=\columnwidth]{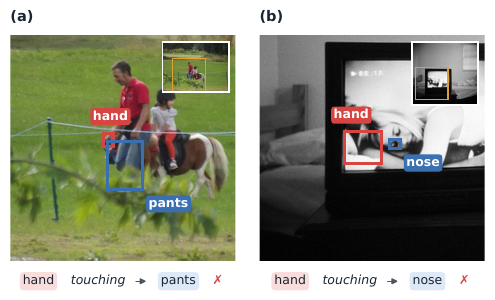}
\caption{Failure cases of relations between small objects (Node-First (SAM3)). (a) The hand and the pants are both correct objects, but the hand does not touch the pants. (b) The hand and the nose in the television picture are both tiny, and the \emph{touching} relation does not hold.}
\label{fig:failure-small}
\end{figure}

\section{Failure Cases}
\label{app:examples}

\subsection{Relations of Small Objects and Parts}
\label{app:small-objects}
Of the 1,316 image relations of Node-First (SAM3), 341 have at least one endpoint whose box covers less than 0.5\% of the image, and 192 of them are correct (56.3\%); of the remaining 975 relations, 676 are correct (69.3\%). Small objects occupy only a few pixels of the relation panel, so the VLM can hardly tell whether they touch or occlude each other. Figure~\ref{fig:failure-small} shows two examples. In \emph{hand touching pants}, both objects are correct, but the hand does not touch the pants. \emph{Hand touching nose} is predicted inside a television picture, where both endpoints are tiny.

\begin{table*}[t]
\centering
\small
\caption{Image-text similarity as a filter for incorrect predictions of Node-First (VLM) on 50 VG150 images. \emph{Object}: SigLIP2 similarity under four error criteria; the main criterion is a wrong label, and the other three involve the box (\emph{label or box}: a wrong label or an unusable box). Objects that could not be confirmed for the relevant field are excluded here; Table~\ref{tab:vg150_human_eval} counts them as incorrect. \emph{Relation}: RelCLIPScore (raw cosine and $z$-scored within each image) and, as a model-free reference, the relative area of the union crop. AUROC 95\% confidence intervals are obtained by bootstrapping over images. \emph{Keep 90\%}: the highest threshold that retains 90\% of correct items, selected on the full set. \emph{Cross-validation (CV)}: the threshold maximizing Youden's $J$, selected on 4/5 of the images and evaluated on the held-out images (5-fold cross-validation repeated 20 times, averaged across folds). For raw RelCLIPScore, correct and incorrect relations have mean scores of 0.247 and 0.245; the thresholds that keep 95\%, 90\%, and 80\% of correct relations are 0.201, 0.209, and 0.221, which remove 3.5\%, 8.6\%, and 20.1\% of incorrect relations (precision 70.4\%, 70.4\%, and 70.7\%); and the CV threshold keeps 25.3\% of all relations.}
\label{tab:similarity-full}
\setlength{\tabcolsep}{3.5pt}
\newcommand{\TwoL}[1]{\begin{tabular}[b]{@{}c@{}}\bfseries #1\end{tabular}}
\resizebox{\textwidth}{!}{%
\begin{tabular}{@{}llrrrrrrrr@{}}
\toprule
& & & & & \multicolumn{2}{c}{\textbf{Keep 90\%}} & \multicolumn{3}{c}{\textbf{CV}} \\
\cmidrule(lr){6-7} \cmidrule(l){8-10}
\textbf{Level} & \textbf{Score} & \TwoL{Correct /\\incorrect} & \TwoL{Precision\\(\%)} & \TwoL{AUROC\\{[95\% CI]}} & \TwoL{Incorrect\\removed (\%)} & \TwoL{Precision\\(\%)} & \TwoL{Correct\\kept (\%)} & \TwoL{Incorrect\\removed (\%)} & \TwoL{$\Delta$Precision\\(pp)} \\
\midrule
Object (SigLIP2) & Wrong label & 760 / 93 & 89.1 & 0.626 [0.575, 0.675] & 15.1 & 89.6 & 42.9 & 73.8 & +4.2 \\
 & Unusable box & 786 / 79 & 90.9 & 0.664 [0.601, 0.729] & 19.0 & 91.7 & 56.8 & 60.7 & +2.8 \\
 & Loose box & 533 / 332 & 61.6 & 0.641 [0.595, 0.687] & 17.5 & 63.7 & 56.7 & 63.3 & +9.9 \\
 & Label or box & 740 / 107 & 87.4 & 0.645 [0.597, 0.701] & 14.0 & 87.9 & 43.5 & 78.0 & +5.8 \\
\midrule
Relation & RelCLIPScore & 900 / 373 & 70.7 & 0.523 [0.483, 0.567] & 8.6 & 70.4 & 26.5 & 77.2 & +3.4 \\
 & RelCLIPScore, image $z$ & 900 / 373 & 70.7 & 0.544 & -- & -- & -- & -- & -- \\
 & Union-box area & 900 / 373 & 70.7 & 0.582 & -- & -- & -- & -- & -- \\
\bottomrule
\end{tabular}%
}
\end{table*}

\begin{figure*}[t]
\centering
\includegraphics[width=0.75\textwidth]{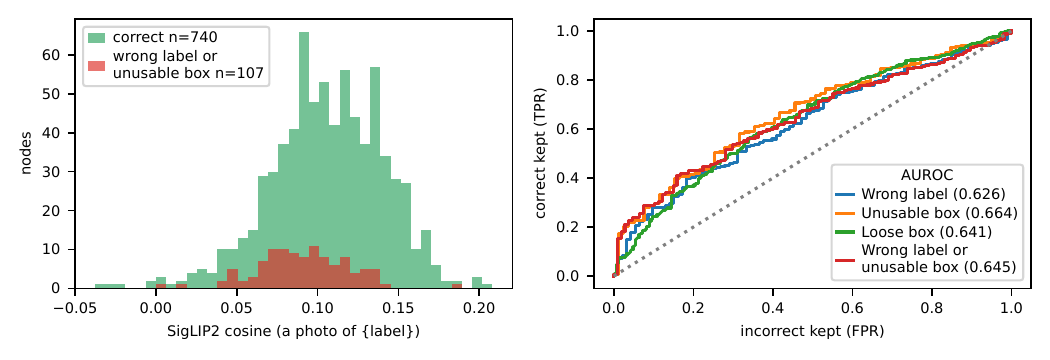}
\caption{Distribution and ROC curves of SigLIP2 similarity. Left: similarity histograms of correct objects and of objects with a wrong label or an unusable box. Right: ROC curves under the four error criteria, with AUROC in the legend. The two distributions overlap heavily.}
\label{fig:siglip2-dist}
\end{figure*}

\subsection{3D Reconstruction Quality}
\begin{figure*}[!t]
\centering
\includegraphics[width=\textwidth]{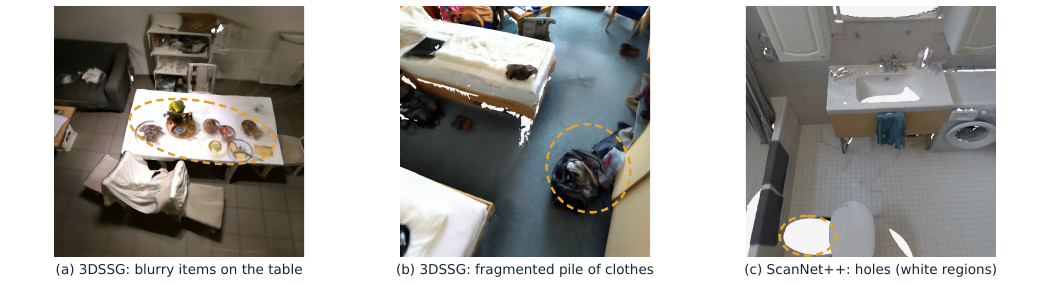}
\caption{3D reconstruction quality. (a, b) The 3DSSG meshes are blurry and fragmented, so the items on the table and the pile of clothes are hard to tell apart. (c) The ScanNet++ reconstruction has sharp textures but unreconstructed holes (white).}
\label{fig:pc-quality}
\end{figure*}

Figure~\ref{fig:pc-quality} compares rendered views from the two datasets. 
The 3DSSG meshes are blurry and fragmented: items on a dining table blur together, and the boundaries of a pile of clothes are hard to distinguish. 
The ScanNet++ reconstructions have sharp textures but contain unreconstructed holes on the floor and walls (white regions). 
Both defects make objects harder to identify and their relations harder to judge, as discussed in Sec.~\ref{sec:failure}.

\section{Full Image-Text Similarity Results}
\label{app:similarity}

Figure~\ref{fig:siglip2-dist} and Tables~\ref{tab:similarity-full} and~\ref{tab:relclip-predicate} give the full results of Sec.~\ref{sec:similarity}. For objects, the main criterion is a wrong label, that is, a category judged wrong (which includes nonexistent objects). We also report three criteria that involve the box: an \emph{unusable box}, too large or too small to identify the object; a \emph{loose box}, any box that is not tight; and a wrong label or an unusable box. These criteria serve only this analysis; Table~\ref{tab:vg150_human_eval} uses the object evaluation of Sec.~\ref{sec:protocol}.

\begin{table*}[t]
\centering
\small
\caption{Per-predicate RelCLIPScore AUROC for the 15 predicates with at least 20 relations. Below 0.5, incorrect relations score higher than correct ones on average.}
\label{tab:relclip-predicate}
\begin{tabular}{@{}lrrr@{\hspace{2.5em}}lrrr@{}}
\toprule
\textbf{Predicate} & \textbf{Corr.\ / incorr.} & \textbf{Prec.\ (\%)} & \textbf{AUROC} & \textbf{Predicate} & \textbf{Corr.\ / incorr.} & \textbf{Prec.\ (\%)} & \textbf{AUROC} \\
\midrule
wearing      & 100 / 21 & 82.6 & 0.465 & behind       & 46 / 9   & 83.6 & 0.302 \\
on           & 70 / 42  & 62.5 & 0.624 & wears        & 44 / 7   & 86.3 & 0.451 \\
in front of  & 74 / 28  & 72.5 & 0.604 & covers       & 30 / 15  & 66.7 & 0.533 \\
contains     & 53 / 26  & 67.1 & 0.611 & part of      & 23 / 21  & 52.3 & 0.435 \\
supports     & 46 / 29  & 61.3 & 0.498 & connected to & 23 / 9   & 71.9 & 0.415 \\
attached to  & 48 / 22  & 68.6 & 0.483 & touching     & 14 / 13  & 51.9 & 0.610 \\
has          & 52 / 16  & 76.5 & 0.354 & holding      & 16 / 5   & 76.2 & 0.438 \\
has part     & 56 / 12  & 82.4 & 0.426 & & & & \\
\bottomrule
\end{tabular}
\end{table*}

\textbf{Setup.} Both experiments use the predictions of Node-First (VLM) on the 50 VG150 images. For objects, we use SigLIP2 (\texttt{google/siglip2-large-patch16-256}) and compute the cosine similarity between the prompt ``a photo of \{label\}'' and the crop of the final predicted box, enlarged by 10\% of its longer side. This analysis asks only whether the label matches the object in the crop and ignores how tight the box is, so it counts more objects as correct (760 of 853) than the object evaluation in Table~\ref{tab:vg150_human_eval} (506 of 875); the 22 objects whose label could not be confirmed are excluded here, whereas Table~\ref{tab:vg150_human_eval} counts them as incorrect. For relations, we use the per-relation term of RelCLIPScore with NegCLIP ViT-B/32 \citep{yuksekgonul2023negclip}, without clipping or image-level aggregation: the cosine similarity between the text ``\{subject\} \{predicate\} \{object\}'' and the crop of the union of the subject and object boxes, without padding. The human judgments are those of the Relation columns of Table~\ref{tab:vg150_human_eval} (900 of 1,273 correct), which do not require exact endpoint localization. If both endpoints must also be correct objects, 430 relations remain correct, and the AUROC is 0.553 [0.507, 0.600].

\textbf{Thresholds.} A conservative threshold that keeps 90\% of correct items raises object precision only from 89.1\% to 89.6\% and slightly lowers relation precision (Table~\ref{tab:similarity-full}). The threshold that maximizes Youden's $J$, selected with image-level cross-validation, removes 73.8\% of incorrect objects but also discards 57.1\% of correct ones, and removes 77.2\% of incorrect relations but also discards 73.5\% of correct ones, raising relation precision by only 3.4 percentage points (Table~\ref{tab:similarity-full}). Across all 1,188 candidate thresholds, the largest Youden's $J$ for relations is 0.072. Normalizing relation scores within each image gives an AUROC of only 0.544, whereas the relative area of the union box alone, without any model, gives a higher AUROC (0.582). Per-predicate thresholds do not help: for 10 of the 15 most frequent predicates, the AUROC is below 0.5 (Table~\ref{tab:relclip-predicate}).

\end{document}